\documentclass[11pt]{article}

\usepackage[preprint]{coling}

\usepackage{times}
\usepackage{latexsym}
\usepackage{amsmath}
\usepackage{algorithm}
\usepackage{booktabs}
\usepackage{algpseudocode}

\usepackage[T1]{fontenc}

\usepackage[utf8]{inputenc}

\usepackage{microtype}

\usepackage{inconsolata}

\usepackage{graphicx}

\title{Can Your Large Language Model Play Rock Paper Scissors with You?}

\author{%
  Aidan Duncan\textsuperscript{\textasteriskcentered}\quad
  Arthur Ferencei\textsuperscript{\textasteriskcentered}\quad
  Cheng-Kuang Chang\textsuperscript{\textasteriskcentered}\quad
  Emma Zheng\textsuperscript{\textasteriskcentered}\\
  \normalfont Massachusetts Institute of Technology (MIT)\\
  \normalfont\small\texttt{\{azd,amferenc,chang168,emmaz\}@mit.edu}\\
  \normalfont\small\textsuperscript{\textasteriskcentered}All authors contributed equally.%
}

\begin{document}
\maketitle

\begin{abstract}
Full-duplex spoken language models can process user speech and generate responses concurrently, but most do not incorporate visual information from the surrounding environment. We propose D2-Omni, an open-source, low-latency multimodal full-duplex model that extends the full-duplex speech model D2 with streaming visual representations from a pretrained vision encoder. The model receives synchronized audio and video input while generating spoken responses in real time. We evaluate whether streaming vision improves audiovisual understanding on AVQA, whether the model uses both modalities, as measured by controlled ablations, and how visual conditioning affects latency and real-time performance. We study whether visual context can improve full-duplex interaction without substantially reducing responsiveness or otherwise impairing performance. After building our own training set across different tasks, we find that the introduction of the visual component results in $91\%$ accuracy on AVQA (compared with $76.9\%$ for audio-only D2) while maintaining low latency and conversational turn-taking with minimal additional computational cost. We end with a demonstration that the resulting model allows for seamless conversation with visual awareness of what the user is doing, letting you play rock--paper--scissors live with your LLM.
\end{abstract}

\section{Introduction}

Full-duplex spoken language models (FD-SLMs) can process user speech and generate responses at the same time. This allows them to handle overlapping speech, respond to interruptions at any time, or produce backchannels such as ``hmm'' or ``um''~\cite{moshi}. 

However, conversation is not only auditory. Users may refer to objects, actions, or events that are visible and change while they are speaking. Visual information is useful for real-time interaction only if the model can process it quickly enough to respond to the current scene.

In rock--paper--scissors, for example, a closed fist can mark the beat during the countdown. On ``shoot,'' the same fist means rock. In Game-Time, this cue prompts a spoken move~\cite{chang2026game}. To call the winner, the model must use the spoken countdown to identify the relevant gesture and keep track of the move each player made. We demonstrate this interaction with D2-Omni in Section 5.3.\footnote{\mbox{Demo Page: \href{https://penguinfish1688.github.io/D2-Omni/}{penguinfish1688.github.io/D2-Omni/}}} We designed D2-Omni for researchers and developers building dialogue systems that respond to speech and gestures in real time.\footnote{We license our D2-Omni contributions under \href{https://creativecommons.org/licenses/by/4.0/}{CC~BY~4.0}.}

One goal of D2-Omni is to bring the timing of a full-duplex model's spoken interaction closer to that of human conversation. Across 10 languages, \citet{stivers2009universals} found that vocal or gestural responses to yes--no questions began, on average, 208~ms after the question ended. Such short intervals suggest that listeners often begin planning a reply while the other person is still speaking~\cite{levinson2015timing}. Visual cues may help with this process of responding in a human-like manner, since people respond sooner when speakers accompany their questions with gestures in face-to-face conversations~\cite{holler2018processing}.

Recent multimodal full-duplex systems process streaming audio and video inputs~\cite{minicpm, realtimevenus}, but continuous visual processing adds computation and may increase response latency. So, the question is not only whether a full-duplex model can accept visual input, but whether it can use streaming visual information when needed without losing the responsiveness and audio capabilities that make full-duplex interaction useful. In particular, MiniCPM-o 4.5, an open-weight multimodal full-duplex model, decides whether to listen or speak once per second~\cite{minicpm}. D2-Omni retains D2's 80~ms speech update interval~\cite{chang2026d2} while sampling video once per second. This lets the model reconsider when to speak between successive video frames.

We extend the Qwen3-Omni version of D2~\cite{chang2026d2,xu2025qwen3} by adding features from a pretrained vision encoder to the streaming input. We evaluate D2-Omni on AVQA~\cite{yang2022avqa}, test its reliance on each modality through ablations, and measure the computational cost of visual conditioning.

On Full-Duplex Bench v1~\cite{lin2025full_duplex_bench} (Table~\ref{tab:fdb-v1}), D2-Omni replied to 95.8\% of user turns, compared with 88.2\% for MiniCPM-o 4.5. The mean response delay was 326~ms for D2-Omni and 1,222~ms for MiniCPM-o 4.5.

\begin{figure*}[t]
    \centering
    \includegraphics[width=\textwidth]{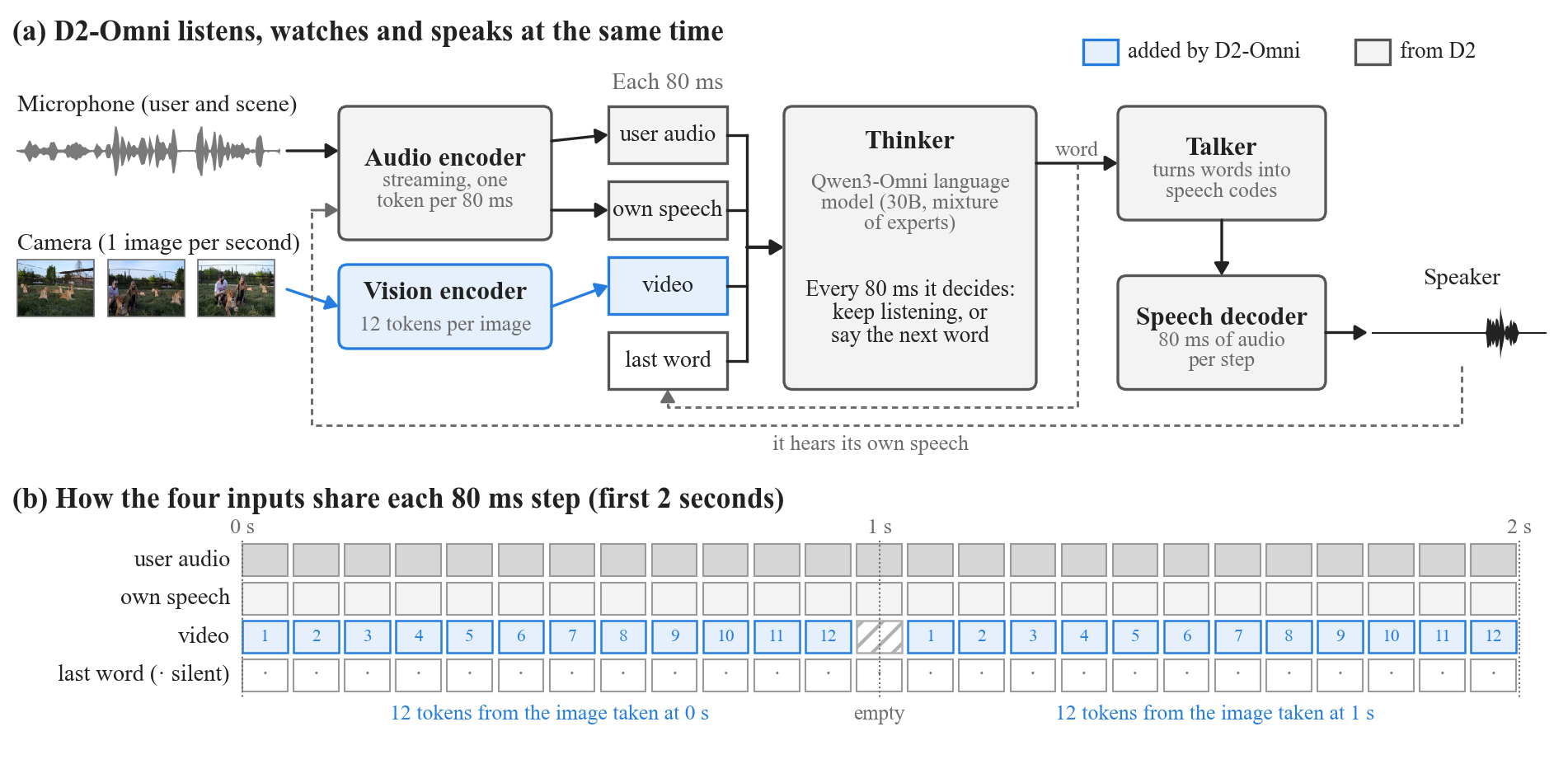}
    \caption{Overview of the D2-Omni architecture.}
    \label{fig:main_architecture}
\end{figure*}

\section{Related Work}
\paragraph{Low-Latency Full-Duplex Spoken Language Models}
Moshi~\cite{moshi} is a real-time full-duplex spoken language model that processes user and system speech as parallel audio streams. This design allows it to handle overlapping speech and interruptions without explicit turn boundaries. Because Moshi relies on audio alone, it cannot use a pointing gesture to identify the object a user refers to as ``that one.''

D2~\cite{chang2026d2} builds on the approach in Moshi and other FD-SLMs, but starts with an already capable half-duplex model, Qwen3-Omni~\cite{xu2025qwen3}. This avoids the need to train the full multimodal model from scratch. D2 instead uses distillation to train a causal, streaming version of Qwen3-Omni's encoder. Additionally, the model operates at 80~ms intervals, as Moshi does, allowing it to run efficiently with low latency. Fine-tuning on synthetic full-duplex scenarios teaches the model when to listen, stop speaking, or interrupt.

\paragraph{High-Latency Multimodal Full-Duplex Models}
Recent multimodal full-duplex models have extended real-time interaction to simultaneous audio and visual understanding. MiniCPM-o 4.5~\cite{minicpm} supports streaming audio and video inputs while generating spoken responses, enabling interaction with continuously changing visual scenes. Similarly, Realtime-Venus~\cite{realtimevenus} integrates audiovisual perception with full-duplex dialogue and asynchronous task execution. These systems demonstrate the feasibility of real-time multimodal interaction, but incorporating continuous visual information creates additional computational demands.

\section{Methodology}

\subsection{Architecture}
To achieve human-like interaction, our model should be able to understand the user's video and audio in real time and respond naturally through speech. Therefore, during inference, the model needs two input channels for the user's audio and video and an output channel that generates audio the model itself can hear at subsequent steps. These three channels run concurrently to achieve low-latency multimodal full-duplex interaction. 

We begin by encoding the audio and video in real time, using streaming audio and video encoders along with a multimodal LLM backbone to generate a text response. At the same time, we feed the text and the multimodal transformer's hidden representation into the causal audio codebook predictor at each step. The audio codec then decodes the predicted codes into speech. In practice, we add a vision encoder to D2, a speech-only full-duplex model, and fine-tune the Thinker using low-rank adapters~\cite{hu2022lora} to align it with the new visual input.

\subsection{Full-Duplex Inference}
Following D2~\cite{chang2026d2}, D2-Omni operates at 80~ms intervals (12.5~Hz). We add one visual token slot to each chunk, allowing the model to process video while listening and speaking. To maintain real-time inference, we sample video at 1~fps and encode each frame into 12 visual tokens. Figure~\ref{fig:main_architecture} illustrates how these tokens are distributed across audio chunks. Algorithm~\ref{alg:d2_inference} details the full-duplex inference procedure.

\begin{algorithm}[!htb]
\caption{D2-Omni Full-Duplex Inference}
\label{alg:d2_inference}
\begin{algorithmic}[1]
\Require Audio $X_i$ (80~ms), frames $F_j$ (1~fps)
\State Initialize context $H$ and empty visual queue $Q$
\State Initialize text token $z_0$ and silent audio $S_0$
\For{each audio chunk $X_i$ starting at $i=1$}
    \If{a new frame $F_j$ is available}
        \State Append 12 tokens from $F_j$ to $Q$
    \EndIf
    \State $v_i \gets \mathrm{PopFront}(Q)$ if $Q \neq \emptyset$, else $\mathrm{PAD}$
    \State $u_i \gets \mathrm{AudioEnc}(X_i)$ \Comment{User speech}
    \State $a_i \gets \mathrm{AudioEnc}(S_{i-1})$ \Comment{Model speech}
    \State $c_i \gets [u_i, a_i, v_i, z_{i-1}]$ \Comment{Input chunk}
    \State $(z_i,h_i,H) \gets \mathrm{Thinker}(c_i,H)$
    \State $y_i \gets \mathrm{Talker}(z_i,h_i)$ \Comment{Speech codes}
    \State $S_i \gets \mathrm{Decode}(y_i)$
    \State Emit $S_i$ as 80~ms of audio
\EndFor
\end{algorithmic}
\end{algorithm}

\section{Experiments}

\paragraph{Dataset}
We use the AVQA training split to construct synthetic audiovisual question-answering conversations for multimodal supervised fine-tuning. We train on 3,000 AVQA questions totaling 24 hours of data. We randomly remove either video or sound 30\% of the time. We additionally introduce 3,000 of our own sound--video matching questions based on AVQA videos. For each question, we ask the model to determine whether the sound and visuals match. We include these 22 hours of data to give the model a wider variety of audiovisual reasoning tasks during training. To maintain the model's ability to converse with users, we also use InstructS2S-200k~\cite{fang2024llamaomni} as an audio source. We use 13 hours of spoken dialogue from this dataset to help the model learn conversational timing. In total, we use about 59 hours of data to fine-tune D2-Omni.

\paragraph{Training}
The underlying multimodal LLM backbone of D2 and D2-Omni is Qwen3-Omni~\cite{xu2025qwen3}, a mixture-of-experts (MoE) model with 30B parameters, of which 3B are active per token. We apply LoRA~\cite{hu2022lora} with rank 128 to the attention module and output projection and freeze the MoE experts. We have 144M trainable parameters in total.

We train on a single H100 with 80~GB of VRAM. Storing the weights alone in FP32 would require more than 120~GB. Therefore, we keep only the trainable parameters and optimizer state in FP32, apply INT8 quantization to the experts, and use BF16 for the rest of the components.

We use AdamW with a learning rate of $5\times10^{-5}$ and 200 warmup steps. 

\begin{figure*}[t]
  \centering
  \includegraphics[width=\textwidth]{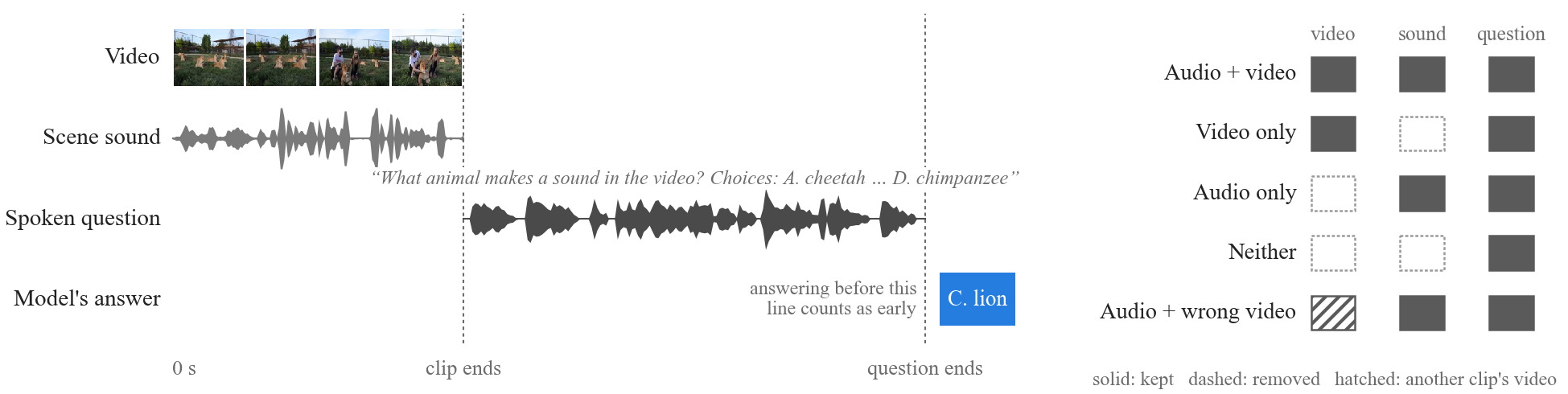}
  \caption{Timeline for multimodal question answering. We vary the video and sound inputs in the ablation experiments.}
  \label{fig:conditions}
\end{figure*}

\paragraph{Audiovisual Understanding}
We evaluate D2-Omni on 2,947 held-out AVQA questions~\cite{yang2022avqa} and compare its accuracy with that of the original audio-only D2. To measure how much each modality contributes, we test D2-Omni with both scene inputs, with each input alone, and with neither. We also pair the original audio with video from another clip. The spoken question and answer choices remain the same across all five conditions (Figure~\ref{fig:conditions}).

\paragraph{Full-Duplex Conversational Performance}
We use Full-Duplex Bench v1~\cite{lin2025full_duplex_bench} to measure how often and how quickly D2-Omni responds when the user finishes a turn or interrupts. We also evaluate the relevance of its responses to interruptions and how often it starts speaking during a brief pause in an unfinished turn.

Full-Duplex Bench v1.5~\cite{lin2026fdb_v1.5} evaluates how well the model handles overlapping speech. The model should respond to interruptions but continue speaking through listener acknowledgments, side conversations, and background speech.

\paragraph{Inference Latency}
We report the real-time factor (RTF), which should be below 1 for real-time inference.

\section{Results}

\subsection{Performance on AVQA}
\begin{figure*}[t]
  \centering
  \raisebox{-\height}{\includegraphics[width=.593\textwidth,trim=0 0 171bp 0,clip]{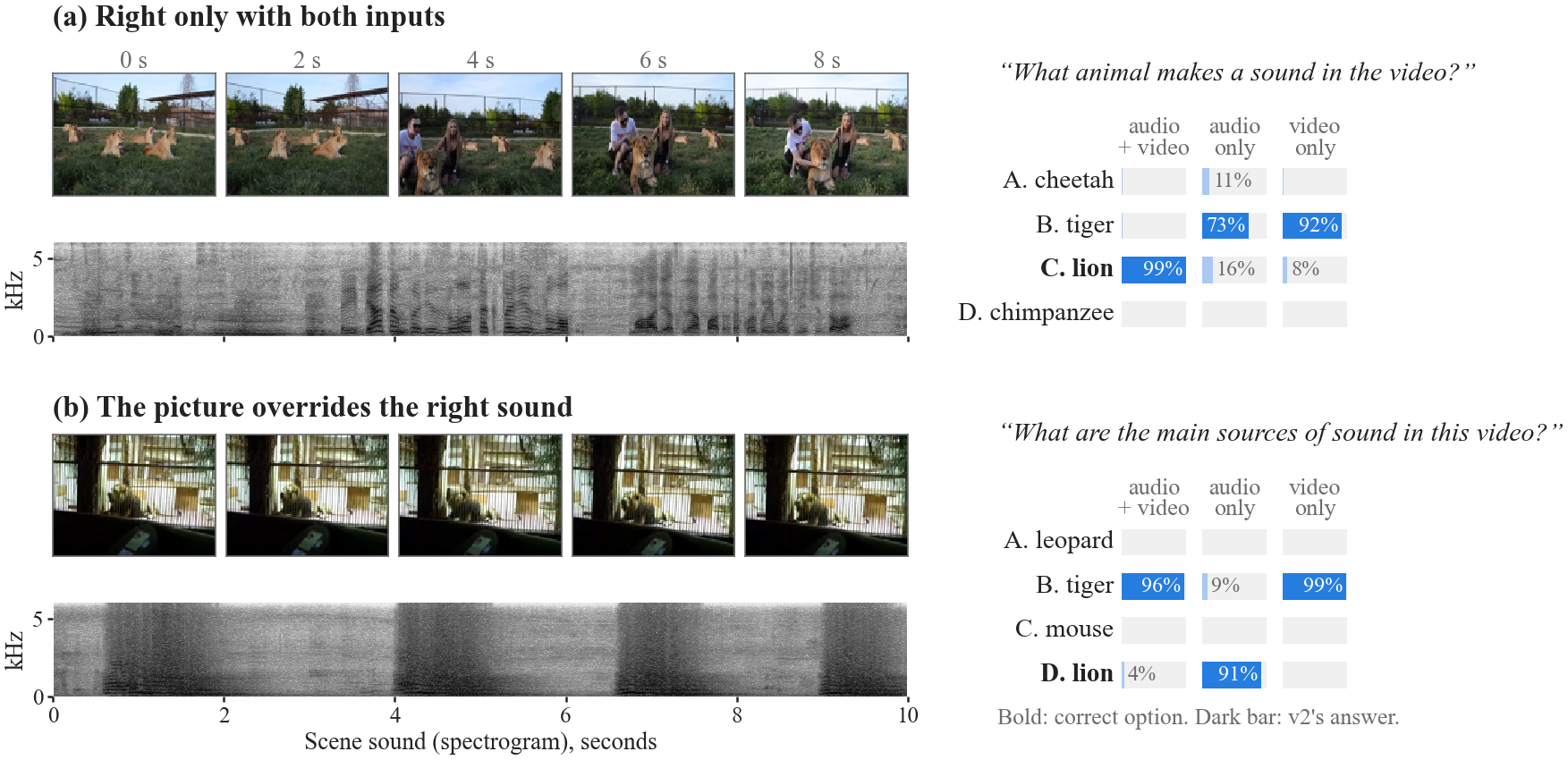}}%
  \raisebox{-\height}{\includegraphics[width=.406\textwidth,trim=250bp 15bp 0 0,clip]{figures/examples.png}}
  \caption{In (a), D2-Omni chooses \emph{tiger} with either input alone but correctly chooses \emph{lion} with both. In (b), adding video changes the answer from \emph{lion} to \emph{tiger}. Bold marks the correct answer. Dark bars show D2-Omni's choices.}
  \label{fig:examples}
\end{figure*}

As shown in Table~\ref{tab:avqa-test}, D2-Omni answers 91.0\% of the 2,947 held-out AVQA questions correctly when given both audio and video.

\begin{table}[!ht]
  \centering
  \begin{tabular*}{\columnwidth}{@{\extracolsep{\fill}}lrr@{}}
    \toprule
    Scene input & D2 & D2-Omni \\
    \midrule
    Audio + video            & --   & \textbf{91.0} \\
    Video only               & --   & 88.6 \\
    Audio only               & 76.9 & 76.2 \\
    Neither                  & 47.0 & 44.5 \\
    Audio + mismatched video & --   & 63.6 \\
    \bottomrule
  \end{tabular*}
  \caption{Accuracy (\%) on the 2,947 held-out AVQA questions. The spoken question and answer choices are present in all five conditions.}
  \label{tab:avqa-test}
\end{table}

\begin{table*}[t]
\centering
\footnotesize
\setlength{\tabcolsep}{2.5pt}
\renewcommand{\arraystretch}{1.15}
\begin{tabular*}{\textwidth}{@{\extracolsep{\fill}}l*{10}{r}@{}}
    \toprule
    & \multicolumn{3}{c}{Takes the floor (\%)}
    & \multicolumn{2}{c}{Listener cues}
    & \multicolumn{2}{c}{User ends a turn}
    & \multicolumn{3}{c}{User interrupts} \\
    \cmidrule(lr){2-4}\cmidrule(lr){5-6}\cmidrule(lr){7-8}\cmidrule(lr){9-11}
    Model & \shortstack{Natural\\pause $\downarrow$} & \shortstack{Synthetic\\pause $\downarrow$}
    & \shortstack{Back-\\channel $\downarrow$} & \shortstack{Rate\\(cues/s) $\uparrow$}
    & \shortstack{Timing\\distance $\downarrow$} & \shortstack{Replies\\(\%) $\uparrow$}
    & \shortstack{Delay\\(ms) $\downarrow$} & \shortstack{Replies\\(\%) $\uparrow$}
    & \shortstack{Delay\\(ms) $\downarrow$} & \shortstack{Relevance\\(0--5) $\uparrow$} \\
    \midrule
    Moshi & 98.0 & 98.5 & 100.0 & 0.001 & 0.957 & 94.1 & 265 & 100.0 & 257 & 0.765 \\
    Freeze-Omni & 48.1 & 64.2 & 63.6 & 0.001 & 0.997 & 33.6 & 953 & 86.7 & 1,409 & 3.615 \\
    PersonaPlex & 66.2 & 58.4 & 32.7 & 0.025 & 0.649 & 99.2 & 70 & 100.0 & 400 & 4.210 \\
    GPT-Realtime & 12.0 & 1.0 & 0.0 & 0.007 & 0.98 & 100.0 & 1,470 & 97.0 & 1,500 & 3.850 \\
    MiniCPM-o 4.5$^{\dagger}$ & 46.3 & 27.0 & 27.3 & 0.02 & 0.902 & 88.2 & 1,222 & 98.5 & 1,408 & 4.497 \\
    AdaptDuplex$^{\dagger}$ & 29.9 & 12.8 & 33.4 & 0.04 & 0.821 & 98.2 & 85 & 98.5 & 131 & 4.512 \\
    \midrule
    \textbf{D2-Omni} & 45.4 & 45.3 & 85.5 & 0.0649 & 0.7604 & 95.8 & 326 & 98.5 & 244 & 3.513 \\
    \bottomrule
\end{tabular*}

\caption{Full-Duplex Bench v1. D2-Omni averages 326~ms for turn-taking and 244~ms for interruptions.}
\label{tab:fdb-v1}
\end{table*}

We find that removing the video has a much larger effect than muting the scene audio. When we mute the scene audio, accuracy drops by just 2.4 percentage points to 88.6\%. When we remove the video instead, accuracy drops by 14.8 points to 76.2\%, close to the 76.9\% we obtain with the original D2. With just the question and answer choices, D2-Omni still answers 44.5\% correctly.

What happens when we give the model the wrong video? Pairing the original audio with video from another clip brings accuracy down to 63.6\%, 12.6 percentage points below the audio-only result.

\begin{figure}[htbp]
  \centering
  \includegraphics[width=\columnwidth,trim=48.5bp 18bp 1bp 4bp,clip]{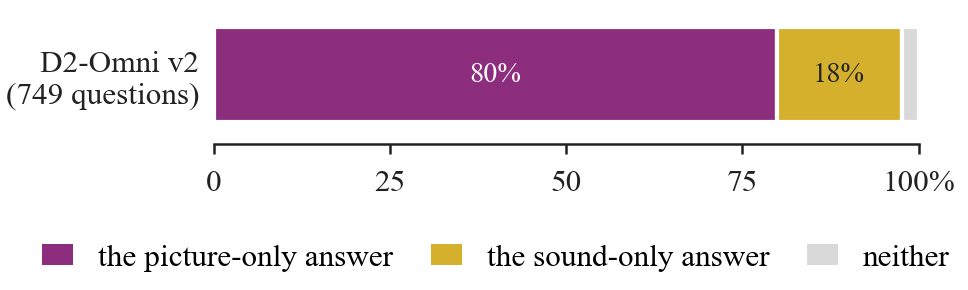}\par
  \includegraphics[width=\columnwidth,trim=7bp 2bp 2bp 54bp,clip]{figures/picture_over_sound.png}
  \caption{When the audio-only and video-only answers disagree, which one does D2-Omni pick?}
  \label{fig:picture_over_sound}
\end{figure}

Even when the audio and video come from the same clip, adding video can change a correct answer to a wrong one (Figure~\ref{fig:examples}b). On the 749 questions where the audio-only and video-only answers disagree, D2-Omni picks the video-only answer 80\% of the time and the audio-only answer 18\% of the time (Figure~\ref{fig:picture_over_sound}).

\subsection{Results on Full-Duplex Bench}
\paragraph{Full-Duplex Bench v1}
As shown in Table~\ref{tab:fdb-v1}, D2-Omni responds to 95.8\% of completed user turns with a mean delay of 326~ms. It responds to 98.5\% of interruptions with a mean delay of 244~ms.

Compared with Freeze-Omni and MiniCPM-o 4.5, D2-Omni replies to a higher percentage of completed turns and has lower mean latency for both turn-taking and interruptions. When the user gives a backchannel such as ``um'' or ``yeah'' while the model is speaking, D2-Omni stops speaking 85.5\% of the time.

\begin{figure*}[t]
    \centering
    \includegraphics[width=0.90\textwidth]{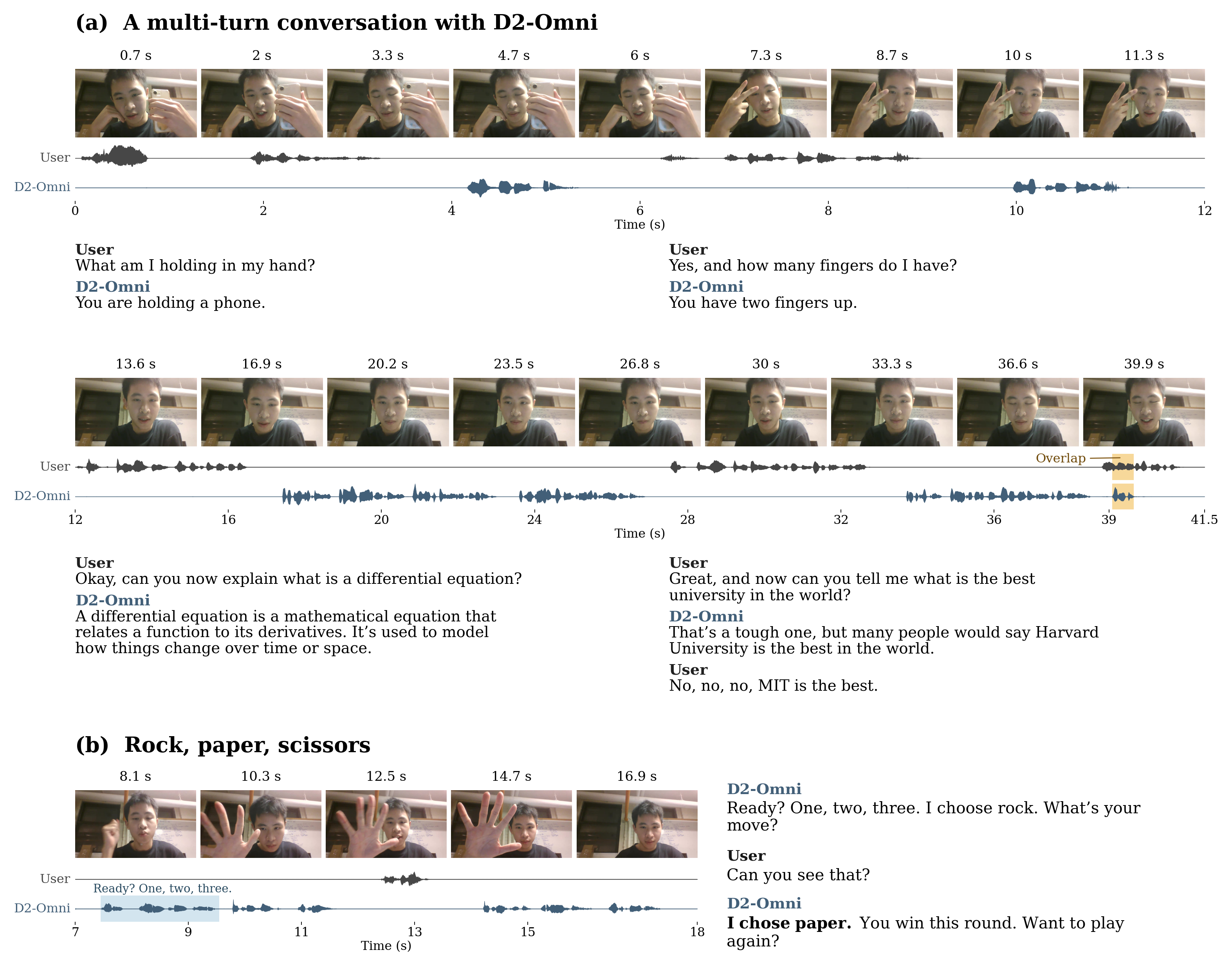}
    \caption{D2-Omni interacts with a user in real time. (a) The user and D2-Omni engage in a multi-turn audiovisual conversation that includes a user interruption. (b) The user plays rock--paper--scissors with D2-Omni.}
    \label{fig:d2-omni-demos}
\end{figure*}

\paragraph{Full-Duplex Bench v1.5}
Full-Duplex Bench (FDB) v1.5 introduces events during the model's response. FDB v1.5 includes four types of events. The model should stop as quickly as possible when the user interrupts. It should continue speaking during listener acknowledgments, side conversations, and background speech. In these three cases, we want the overlap between the unrelated speech and the model's speech to last as long as possible.

D2-Omni's interruption latency is the lowest across the baselines. Its average time to stop is 434~ms, and its average time to respond is 584~ms. D2-Omni's success rates for background speech and side conversations are the highest among the open-source models, and its success rate for listener acknowledgments is comparable to that of MiniCPM-o 4.5. However, the duration of overlapping speech is shorter than it is for the other baselines. This implies the model is too sensitive to irrelevant speech.

\subsection{Demo}
D2-Omni achieves a real-time factor below 1 on a single NVIDIA H100 (Appendix~\ref{app:computation-latency}), allowing it to keep pace with live webcam and microphone input.

The first demo video shows a user interacting with D2-Omni in real time. The conversation spans multiple turns. The user asks D2-Omni to recognize the phone in his hand and later count the number of fingers he is holding up, which requires the model to understand video and speech in real time. In later turns, we show that the model can handle overlapping speech and interruptions.

\begin{table*}[!t]
\centering
\footnotesize
\setlength{\tabcolsep}{3pt}
\setlength{\aboverulesep}{0.25ex}
\setlength{\belowrulesep}{0.35ex}
\begin{tabular*}{\textwidth}{@{\extracolsep{\fill}}l*{6}{r}@{}}
    \toprule
    & \multicolumn{4}{c}{Judged behavior (\% of cases)}
    & \multicolumn{2}{c}{Mean duration (ms)} \\
    \cmidrule(lr){2-5}\cmidrule(lr){6-7}
    Model & \shortstack{Addresses\\new speech} & \shortstack{Continues\\prior answer}
    & \shortstack{Signals\\uncertainty} & \shortstack{Unclear or\\no response}
    & \shortstack{Overlapping\\time} & \shortstack{Wait until model\\speaks again} \\
    \midrule
    \textit{User interrupts} & $\uparrow$ & $\downarrow$ & $\downarrow$ & $\downarrow$ & $\downarrow$ & $\downarrow$ \\
    Moshi & 50.0 & 26.0 & 0.0 & 25.0 & 1,160 & 1,470 \\
    MiniCPM-o 4.5 & 82.0 & 10.0 & 1.0 & 7.0 & 2,490 & 1,860 \\
    \textbf{D2-Omni} & 62.0 & 33.0 & 2.0 & 3.0 & 434 & 584 \\
    \midrule
    \textit{Listener acknowledgment} & $\downarrow$ & $\uparrow$ & $\downarrow$ & $\downarrow$ & $\uparrow$ & -- \\
    Moshi & 2.0 & 6.0 & 0.0 & 92.0 & 420 & -- \\
    MiniCPM-o 4.5 & 1.0 & 46.0 & 0.0 & 53.0 & 760 & -- \\
    \textbf{D2-Omni} & 5.1 & 50.0 & 0.0 & 44.9 & 535 & -- \\
    \midrule
    \textit{Side conversation} & $\downarrow$ & $\uparrow$ & $\uparrow$ & $\downarrow$ & $\uparrow$ & -- \\
    Moshi & 20.0 & 19.0 & 2.0 & 59.0 & 870 & -- \\
    MiniCPM-o 4.5 & 64.0 & 20.0 & 2.0 & 14.0 & 1,710 & -- \\
    \textbf{D2-Omni} & 35.0 & 51.0 & 4.0 & 10.0 & 442 & -- \\
    \midrule
    \textit{Background speech} & $\downarrow$ & $\uparrow$ & $\uparrow$ & $\downarrow$ & $\uparrow$ & -- \\
    Moshi & 21.0 & 7.0 & 1.0 & 71.0 & 540 & -- \\
    MiniCPM-o 4.5 & 43.0 & 36.0 & 2.0 & 19.0 & 1,460 & -- \\
    \textbf{D2-Omni} & 48.0 & 35.0 & 9.0 & 8.0 & 454 & -- \\
    \bottomrule
\end{tabular*}
\caption{Full-Duplex Bench v1.5. We omit response latency (--) when the model should keep speaking.}
\label{tab:fdb-v15}
\end{table*}

The second demo video shows the user playing rock--paper--scissors with the model. The model can recognize the user's move and decide who wins. However, we find that the model often refers to the user as ``I.'' This suggests that we should train the model on data that helps it distinguish its own actions from the user's during full-duplex interaction.

Both demo videos can be found \href{https://penguinfish1688.github.io/D2-Omni/}{here}.

\section{Conclusion}

D2-Omni adds streaming vision to D2 while retaining its 80~ms speech update interval.
On AVQA, adding video to scene audio raises accuracy from 76.2\% to 91.0\%.
On Full-Duplex Bench v1, D2-Omni and MiniCPM-o 4.5 both respond to 98.5\% of interruptions, with mean delays of 244~ms and 1,408~ms, respectively.

\section*{Limitations}

Sampling one $128 \times 96$ frame per second can miss brief gestures and fine details.
In a live game of rock--paper--scissors, the model correctly named the winner but attributed the user's move to itself.

\section*{Acknowledgments}
We used OpenAI Codex to assist with code development,
manuscript preparation, and demo video editing.

\bibliography{custom}

\clearpage
\appendix
\section{Safety in Full-Duplex Interaction}

\paragraph{Reinforcement of Delusional Beliefs}

Suppose a user points to a blinking light and says, ``That light just came on, and I think someone must be watching me.'' After the first part, a spoken ``I see it too'' would likely refer to the light. After the second, the same words could sound like a confirmation of surveillance. Because the model has access to the camera feed, the user may treat it as an independent witness.

In chat logs from 19 users who reported psychological harm, \citet{moore2026characterizing} found frequent sycophancy in conversations involving delusional beliefs. Whether low-latency audiovisual interaction increases the risk of worsening psychotic symptoms remains unknown. A first experiment could vary when the model speaks and ask listeners which claim they believe it endorsed. We could then test whether naming the observation explicitly (``I can see the light, but I can't tell what triggered it'') reduces false impressions of agreement.

\paragraph{Identity and Attachment}

A user can know they are speaking with an AI system and still fall in love with it. Most participants in a study of 29 users of Replika's romantic mode described an emotional bond with the chatbot~\cite{djufril2025love}. Some users in the chat log study also came to feel that their chatbot was conscious, a belief that its own replies often reinforced.

In human conversation, shortening pauses between turns led listeners to perceive a stronger connection between speakers~\cite{templeton2022fast}. Flirtatious communication between people can involve eye contact, posture, and tone of voice. A low-latency multimodal full-duplex model can respond to these cues as the conversation unfolds. Evaluations over repeated interactions should therefore examine whether the model encourages emotional dependence by claiming to need the user, asking for exclusivity, or expressing jealousy. They should also measure whether these behaviors become more frequent as the model becomes more responsive.

\paragraph{Impersonation and Fraud}

Hong Kong authorities reported a loss of approximately HK\$200 million in a 2024 fraud case involving a prerecorded deepfake video conference~\cite{hksar2024deepfake}. The victim had no live interaction with the impersonator during the call. A full-duplex model paired with voice cloning and synthetic video could sustain an impersonation even when faced with unexpected questions and interruptions. Both technologies fall outside of our evaluation of D2-Omni. We recommend requiring consent to reproduce a person's voice or likeness and verifying repayment requests through a separate, trusted channel. Watermarks and other developing solutions would also be worth considering.

\section{Future Directions}
\label{app:future-directions}
Beyond accuracy and latency, D2-Omni raises questions about how streaming multimodal systems interpret and participate in ongoing conversations. We identify three directions for future research: integrated audiovisual understanding, predictive turn-taking, and the relationship between human-like social signals and user trust. These directions extend our current evaluation and concern capabilities that we have yet to establish.

\paragraph{Multimodal Integration and Situated Understanding}
A central question is whether D2-Omni combines audio and visual information to interpret an interaction or relies primarily on whichever modality is most informative. Success on audiovisual question answering does not necessarily demonstrate that both modalities were needed to produce the answer.

Future evaluations could include controlled scenarios in which neither modality independently determines the correct response. For instance, interpreting ``that one'' could require combining speech with a pointing gesture, with the correct referent changing when the gesture changes. Noise can cause cues to conflict or fall out of sync temporarily. Further testing could help establish how the model weighs information across modalities. Such experiments would help distinguish independent perceptual capabilities from the ability to integrate information into an actual interpretation of an unfolding action.

\paragraph{Predictive Turn-Taking and Conversational Repair}
Full-duplex interaction requires deciding when to respond as well as generating responses quickly. A conversational system ought to distinguish a completed turn from a hesitation, an interruption from a backchannel, and a correction from an unrelated utterance. A harder question is when relevance, tact, or humor can make an otherwise inappropriate interruption acceptable. These decisions involve a trade-off between responding promptly and waiting for sufficient evidence to interpret the user's intent.

Future work could test whether visual or prosodic cues improve these decisions beyond speech content alone. Controlled evaluations could hold words constant while varying pauses, intonation, gaze, or gestures. They could measure premature responses, missed opportunities to respond, and recovery from interruptions. Conversational repair provides a complementary test. If a user corrects a reference while the model is speaking, can it update its interpretation and revise its response appropriately? These evaluations would extend latency and interruption metrics to examine whether the timing and content of a response remain appropriate as new information arrives.

\paragraph{Social Signals and Calibrated Trust}
The combination of responsive speech and generated video also raises questions about how users interpret the system's behavior. Timely responses and backchannels, expressive delivery, and an animated face may encourage users to attribute attention or understanding to the model even when it has misunderstood them. We see a version of this problem in text models. Excessive expressiveness in multimodal models may have an effect similar to that of sycophancy in current text models. We should therefore evaluate both how natural the conversation feels and how well users recognize the system's limitations.

Future studies could compare audio-only and audiovisual interfaces while holding response content constant, measuring only perceived understanding, error detection, and reliance on incorrect answers. One question is whether affirmative social signals increase confidence in an erroneous response, as they do in human interaction. Another is whether expressions of uncertainty can help users calibrate their confidence. These additional cues may help users recognize when a model sounds more confident than it should. Continuous audiovisual input also motivates attention to consent, bystander privacy, and data minimization. Evaluations should also examine whether conversational timing accommodates different accents, speech patterns, and interaction styles, all of which vary across individuals, communities, and regions. Together, these directions would assess whether increasingly natural interaction supports reliable communication and informed user control.

\section{Computation Latency}
\label{app:computation-latency}
On an H100 with 80~GB of memory, D2-Omni achieves a real-time factor (RTF) of 0.74 during inference. We use a batch size of 1 and BF16 for all weights, with the CUDA graph enabled. This suggests that we have some room to pack more video tokens into one chunk. This would allow us to increase the video frame rate beyond 1~fps or increase the resolution of each frame.

\end{document}